\documentclass{midl}
\usepackage{booktabs}
\usepackage{wrapfig,needspace}
\usepackage{placeins}
\newcounter{result}

\defcitealias{GDPR2016}{GDPR}

\title[Machine Unlearning via Decomposable LoRA Adaptation]{Machine Unlearning via Decomposable LoRA Adaptation for Brain MRI Segmentation}
\author[Kamakshidasan Richards Tasdizen]{%
  \centering\Name{Adhitya Kamakshidasan\nametag{$^{1,2}$}\quad
  Tyler Richards\nametag{$^{3}$}\quad
  Tolga Tasdizen\nametag{$^{1,4}$}}\\
  \addr $^{1}$ Scientific Computing and Imaging Institute\\
  \addr $^{2}$ Kahlert School of Computing\\
  \addr $^{3}$ Department of Radiology and Imaging Sciences\\
  \addr $^{4}$ Department of Electrical and Computer Engineering\\
  \addr University of Utah, Salt Lake City, Utah, USA\endgraf}

\begin{document}

\maketitle
\thispagestyle{empty}

\begin{abstract}%
A patient may initially share data for medical AI research but may later withdraw consent. By then, the data may have already shaped an AI model that took substantial time and computing resources to train. We investigate how to remove the contributions of such patients without retraining the model or losing what the model has learned from other patients, in the context of whole-tumor glioma segmentation on brain MRI. Building on low-rank adaptation (LoRA), we train a surrogate model to predict an update for each patient. Across 698 patients, adaptation improved segmentation performance for both Swin UNETR and nnFormer. Even after we withdrew 75\% of patient contributions, average performance remained within 0.2 percentage points of the pre-withdrawal score for both models. Our method removes a stored patient contribution from the model in milliseconds, avoiding the cost of refitting standard LoRA adapters or repeating full fine-tuning.
\end{abstract}

\section{Introduction}
As artificial intelligence (AI) technologies evolve, a growing tension has emerged between the use of patient data to develop robust models and patients' rights to withdraw their data after consent has been granted. This tension is particularly relevant in medical imaging, where data is highly sensitive, increasingly identifiable, and often reused long after initial collection. Regulatory approaches to patient data rights vary internationally and continue to evolve. In the European Union, the General Data Protection Regulation~\citepalias{GDPR2016} explicitly recognizes a ``right to erasure'' under Article 17, allowing individuals to request deletion of their personal data, including data used in algorithm development. In the United States, privacy protections vary across states, with California, for example, recognizing individuals' rights to request deletion of their personal data, including in contexts involving AI systems. As AI models move closer to clinical deployment, healthcare institutions must anticipate how evolving legal expectations may impact established practices and constraints.

Patients may seek removal of their data from AI models for a variety of legitimate reasons including changes in personal values, heightened concerns about privacy or data breaches, or discomfort with commercial use of medical data. These concerns are amplified by growing evidence that medical imaging data may be inherently identifiable, even when properly de-identified to standard practices at the time. For instance, \citet{Packhauser2022} showed that deidentified chest radiographs could be matched to individual patients with over 95\% accuracy, even across examinations separated by more than a decade, effectively rendering the imaging data biometric in nature. 3D imaging modalities which include the face pose particular risks, as volumetric data can be rendered to reconstruct facial contours, enabling direct visual identification of patients~\citep{Schwarz2019}.

Critically, patient withdrawal from AI research cannot be addressed simply by removing data from stored datasets. Once a model has been trained, patient-specific information remains encoded within the model's parameters~\citep{Gupta2021}. Fully retraining a model without the withdrawn data is often impractical due to the substantial computational and financial costs associated with training modern deep learning systems. As a result, honoring patient withdrawal at the model level remains challenging, even as ethical and legal expectations for data removal continue to grow. 

\emph{Machine unlearning}~\citep{Cao2015} aims to remove the influence of selected training data from a trained model without requiring full retraining. However, achieving machine unlearning in a medical AI setting remains challenging since the contributions of multiple patients are often entangled within shared model parameters~\citep{Bourtoule2021}. In medical imaging, patients may form \emph{cohorts} defined by institution, dataset origin, or shared imaging characteristics.

We investigate these challenges in the context of glioma segmentation from magnetic resonance imaging (MRI) volumes. Gliomas are the most common malignant primary brain tumors in adults, posing significant clinical challenges due to their infiltrative growth and often poor prognosis. Accurate glioma segmentation can be highly valuable for optimal radiation treatment planning, monitoring response to therapy, early detection of disease progression, and the collection of objective clinical trial data. However, manual delineation requires substantial expert effort and is constrained by limited neuroradiologist capacity, motivating the development of automated AI-based segmentation models. Developing models that generalize across patient populations requires training data that captures variations in imaging protocols, demographics, and tumor characteristics~\citep{Pati2022}. At the same time, training models on diverse data makes isolating and removing individual patient contributions challenging without extensive retraining.

The main contributions of this work are as follows: (i) we propose a framework for withdrawing individual patient contributions from cohort adapters without retraining the model; (ii) we evaluate the proposed framework for whole-tumor glioma segmentation across multiple MRI datasets; and (iii) we verify how segmentation performance changes as patient contributions are progressively withdrawn from cohort adapters.

\section{Related Work}
\paragraph{Machine Unlearning.}
A central challenge in machine unlearning is removing the influence of selected training data without incurring the computational cost of retraining a model from scratch. Prior work has addressed this challenge primarily through two directions: (i) designing learning procedures that facilitate efficient data removal and (ii) approximating the outcomes of training without selected samples. \citet{Cao2015} express suitable learning algorithms through summations, allowing individual contributions to be removed by updating those sums. Similarly, \citet{Bourtoule2021} partition training data into independent subsets, allowing only the affected portions of the model to be retrained following a deletion request. Although these studies adopt different strategies, both demonstrate the benefits of accounting for future data removal during training. Relevant to our work, \citet{Georgiev2025} use data attribution to estimate the predictions of a model retrained without selected samples, and then fine-tune the original model to match these estimates. In contrast, we employ a learned surrogate to approximate parameter updates resulting from model adaptation rather than model outputs.

\paragraph{Unlearning in Medical Imaging.}
Medical imaging models trained on heterogeneous cohorts should support withdrawal of individual patients or entire cohorts without full retraining, as rebuilding the model on all remaining data after each withdrawal request incurs substantial computational costs and delays the removal process. For example, \citet{Fraboni2023} investigate federated unlearning in collaborative prostate MRI segmentation, supporting institutional-level withdrawal. Similarly, \citet{Ong2025} investigate individual-image and institution-level withdrawal in federated colorectal cancer histology classification. Beyond accommodating different levels of withdrawal, an effective unlearning method should preserve predictive performance on the remaining data. \citet{Xue2024} investigate unlearning in MRI reconstruction by examining the removal of reconstruction hallucinations while maintaining reconstruction quality. More closely related to our work, \citet{Datta2025} employ a student-teacher framework to remove selected learned information while preserving segmentation performance on retained data, whereas we investigate parameter-efficient model adaptation as an alternative approach to unlearning.

\paragraph{Low-Rank Adaptation.}
Medical AI models often need to be adapted to different clinical applications, patient populations, and institutional settings. However, adapting large pretrained models by updating all their parameters can be computationally expensive and resource-intensive. Parameter-efficient fine-tuning methods have emerged as a practical alternative, enabling models to adapt to new data while updating only a small fraction of their parameters. Among these, \textit{Low-Rank Adaptation} (LoRA)~\citep{Hu2022} has become a widely adopted approach. LoRA freezes the pretrained model parameters and introduces small trainable modules, known as adapters, into selected layers of the network, where weight updates are represented using two low-rank matrices. This allows the same pretrained model to be efficiently adapted to different clinical applications or institutions by training separate adapters without modifying the underlying model.

LoRA has also been used in the context of machine unlearning; for example, \citet{Hu2025} partition training data into disjoint subsets, train separate LoRA adapters for each subset, and combine them through sample-adaptive parameter aggregation, retraining only the affected adapters upon data withdrawal. In contrast, our work investigates LoRA-based adaptation across heterogeneous medical imaging cohorts while allowing individual patient contributions to be withdrawn from cohort adapters without retraining.

\paragraph{Glioma Segmentation.}

Glioma segmentation is a well-studied problem in medical imaging, making it a suitable setting for investigating machine unlearning due to the availability of established datasets and pretrained models. The Brain Tumor Segmentation (BraTS) benchmark~\citep{Menze2015}, UCSF-PDGM~\citep{Calabrese2022}, UPenn-GBM~\citep{Bakas2022}, and the glioblastoma MRI dataset described by \citet{Filimonova2026} (hereafter Eurasia-GBM) provide multimodal MRI scans with tumor annotations for evaluating whole-tumor segmentation across cohorts. To study patient withdrawal on these datasets, we use two segmentation backbones. Swin UNETR~\citep{Hatamizadeh2022} combines a hierarchical Swin Transformer encoder with a convolutional decoder to capture multiscale representations, while nnFormer~\citep{Zhou2023nnFormer} interleaves convolutions with local and global self-attention.

\section{Approach}
\begin{figure}[htbp]
    \centering
    \includegraphics[width=\linewidth]{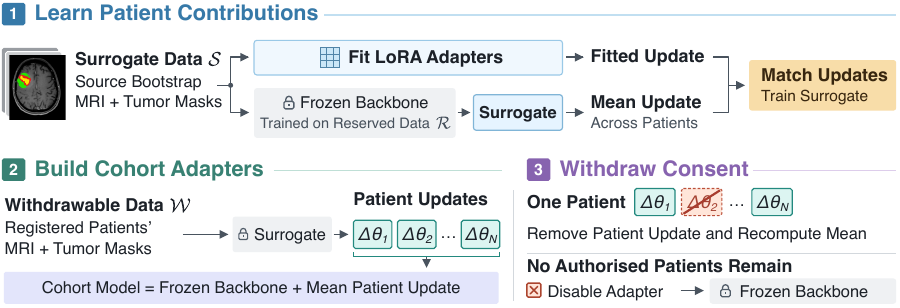}
    \caption{The surrogate learns patient contributions to the LoRA layers from source bootstraps. Removing registered contributions updates the cohort adapter when consent is withdrawn.}
    \label{fig:unlearning-framework}
\end{figure}

We present a framework for adapting medical image segmentation models to support data withdrawal without retraining (Figure~\ref{fig:unlearning-framework}). Our framework considers three mutually exclusive patient sets for a given model. We use \emph{reserved data} $\mathcal{R}$ to train the segmentation backbone and \emph{surrogate data} $\mathcal{S}$ to learn how each patient contributes to model adaptation, while \emph{withdrawable data} $\mathcal{W}$ comprise patients organised into cohorts.

\subsection{Model Formulation}

Let $f_{\theta}$ denote a pretrained backbone with parameters $\theta$, trained using $\mathcal{R}$. The backbone parameters remain frozen during subsequent adaptation. For each patient $i$, we represent model adaptation through an additive parameter update. Following the low-rank formulation of \citet{Hu2022}, we define a patient update to a $d \times d$ weight matrix at layer $\ell$ as $\Delta\theta_i^{(\ell)} = U_i^{(\ell)}(V_i^{(\ell)})^\top$, where $U_i^{(\ell)}, V_i^{(\ell)} \in \mathbb{R}^{d\times r}$ and $r \ll d$. We use $\Delta\theta_i$ to collectively represent the updates across all adapted layers.

Let $\mathcal{A}\subseteq\mathcal{W}$ denote the authorised patients within a given cohort. We construct a cohort-specific LoRA-based adapter by averaging the patient-specific updates $\Delta\theta_i$ over $\mathcal{A}$, giving the adapted backbone parameters:
\begin{equation}
    \theta_{\mathcal{A}}
    =
    \theta+
    \frac{1}{|\mathcal{A}|}
    \sum_{i\in\mathcal{A}}\Delta\theta_i
    \label{eq:cohort_adaptation}
\end{equation}

Parameters outside the adapted locations remain unchanged. When a patient withdraws, we exclude their contribution and recompute the average over the remaining authorised patients. The backbone parameters $\theta$ remain unchanged. To generate the patient-specific updates $\Delta\theta_i$, we introduce a surrogate model.

\subsection{Surrogate Model}

The surrogate model generates the patient-specific updates $\Delta\theta_i$ in Equation~\ref{eq:cohort_adaptation} from features extracted by the frozen backbone. Let $x_i$ denote the MRI input of patient $i$, and $h_i$ denote the corresponding features extracted from $f_\theta$. A projection head $p$ maps these features to a patient code $z_i = p(h_i)$, which is then passed to decoders $D_\ell$ and $D_{\mathrm{head}}$ to generate parameter updates. For each LoRA-adapted layer $\ell$, $D_\ell$ generates the low-rank factors $(U_i^{(\ell)}, V_i^{(\ell)}) = D_\ell(z_i)$, while $D_{\mathrm{head}}$ generates the additive task-head update $\Delta\theta_i^{(\mathrm{head})} = D_{\mathrm{head}}(z_i)$. Together, the LoRA and task-head updates constitute $\Delta\theta_i$. The projection head and decoders are shared across patients.

\subsection{Surrogate Training}
\label{sec:surrogate_training}

We keep the pretrained backbone $f_{\theta}$ frozen during surrogate training. To learn from different patient combinations, we construct bootstrap samples $\{\mathcal{B}_k\}_{k=1}^{K}$ by sampling patients with replacement within each cohort in $\mathcal{S}$. For each $\mathcal{B}_k$, we fit LoRA adapters and a task-head update using data from the sampled patients. Let $\Delta\theta_k^{(\ell)}$ denote the fitted update at adaptation location $\ell$, where $\mathcal{L}$ includes all LoRA-adapted layers and the task head. We then train the projection head $p$ and decoders $D_\ell$ and $D_{\mathrm{head}}$ such that the average patient-specific contribution over each bootstrap approximates its corresponding fitted update. The surrogate minimises the sum of squared Frobenius norms of the differences between the predicted and fitted updates,

\begin{equation}
    \min_{p,\{D_\ell\},D_{\mathrm{head}}}
    \sum_{k=1}^{K}
    \sum_{\ell \in \mathcal{L}}
    \left\|
    \frac{1}{|\mathcal{B}_k|}
    \sum_{i \in \mathcal{B}_k}
    \Delta\theta_i^{(\ell)}
    -
    \Delta\theta_k^{(\ell)}
    \right\|_F^2,
    \label{eq:surrogate_training}
\end{equation}
where $\Delta\theta_i^{(\ell)}$ is the surrogate-generated contribution for patient $i$. During training, the backbone and fitted targets remain fixed, while the projection head and decoders are optimized to reconstruct the target updates. Once trained, the surrogate is frozen and used to construct model adaptations for cohorts in withdrawable data \(\mathcal{W}\).

\subsection{Cohort Adaptation}

After surrogate training, we freeze the projection head $p$ and decoders $D_\ell$ and $D_{\mathrm{head}}$, while keeping the backbone $f_{\theta}$ fixed. For each cohort in $\mathcal{W}$, the trained surrogate generates patient-specific parameter updates $\Delta\theta_i$ from features extracted by the frozen backbone. The contributions of the authorised patients $\mathcal{A}$ are averaged according to Equation~\ref{eq:cohort_adaptation}, producing a cohort-specific LoRA-based adapter together with a task-head update. These updates are applied to the frozen backbone, and the resulting model is used for all patients in the cohort. We retain each patient's contribution together with their identifier. To support subsequent withdrawal, we maintain a running sum $G$ of the authorised contributions and a patient count $N$:

\begin{equation}
    G = \sum_{i \in \mathcal{A}} \Delta\theta_i,
    \qquad
    N = |\mathcal{A}|.
    \label{eq:contribution_sum}
\end{equation}

For a nonempty authorised set, the model parameters are therefore $\theta_{\mathcal{A}} = \theta + G/N$.

\subsection{Data Withdrawal}

When an authorised patient $j \in \mathcal{A}$ withdraws, we subtract their contribution from the running sum $G$ and remove their stored contribution. The authorised patient set and count are updated accordingly:
\begin{equation}
    G' = G - \Delta\theta_j,
    \qquad
    N' = N - 1,
    \qquad
    \mathcal{A}' = \mathcal{A} \setminus \{j\}.
    \label{eq:patient_unlearning}
\end{equation}

If $N' > 0$, the updated model is obtained by averaging the remaining contributions:
\begin{equation}
    \theta_{\mathcal{A}'}
    =
    \theta + \frac{G'}{N'}
    =
    \theta +
    \frac{1}{|\mathcal{A}'|}
    \sum_{i \in \mathcal{A}'} \Delta\theta_i.
    \label{eq:retained_model}
\end{equation}

Supporting patient-level withdrawal requires only subtracting the withdrawn contribution and renormalising the remaining average, leaving the backbone, surrogate, and retained patient contributions unchanged without retraining. If no authorised patients remain within a cohort, its adapter and task-head update are disabled, restoring the original backbone $f_{\theta}$.

\section{Experiments}
We now evaluate the proposed framework in the context of glioma segmentation.

\subsection{Datasets}

We use four publicly available multimodal brain MRI datasets: BraTS, UCSF-PDGM, UPenn-GBM, and Eurasia-GBM. However, UCSF-PDGM and UPenn-GBM both have a documented overlap with BraTS~\citep{AbbadAndaloussi2025}. Hence, we exclude overlapping BraTS patients and use the remaining 358 preoperative patients as the reserved set $\mathcal{R}$, with 300 for backbone training and 58 for validation. Similarly, for Eurasia-GBM, we include patients from the three largest site--scanner groups, located in Bologna, Karlsruhe, and Novosibirsk. Together, UCSF-PDGM, UPenn-GBM, and the selected Eurasia-GBM groups form the evaluation datasets and contribute 698 patients.

For each patient, we use four MRI modalities (T1, T1ce, T2, and FLAIR). Preprocessing includes skull stripping~\citep{Hoopes2022}, co-registration of the four modalities, registration and resampling to the SRI24 atlas~\citep{Rohlfing2010}, N4 bias-field correction~\citep{Tustison2010}, and z-score intensity normalisation~\citep{Isensee2021}, as needed. We combine all annotated tumor regions into a single binary whole-tumor mask.

\Needspace{16\baselineskip}
\subsection{Cohort Construction}
\label{sec:stratified_data}

\begin{wrapfigure}{r}{0.48\textwidth}
    \centering
    \includegraphics[width=\linewidth]{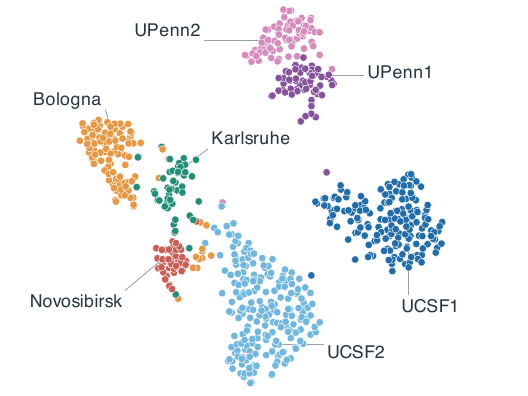}
    \caption{t-SNE of features from the first convolutional layer of Swin~UNETR. Points are colored by cohort and represent patients.}
    \label{fig:swin-evaluation-cohorts}
\end{wrapfigure}
To characterise MRI appearance, we extract feature maps from the first convolutional layer of the frozen backbones. Drawing on the histogram analysis of \citet{Li2019Histogram}, we summarise feature-map values outside the annotated tumor using tail percentiles and skewness, and capture local texture through differences between nearby values. We apply spectral clustering to the patient features and refine the cohort assignments using acquisition metadata (Appendix~\ref{app:cohort-settings}). Figure~\ref{fig:swin-evaluation-cohorts} shows the corresponding t-SNE projection, with points coloured by cohort.

We observe that patients form distinct clusters within both UCSF-PDGM and UPenn-GBM, while patients in Eurasia-GBM tend to cluster by acquisition site. Overall, we identify seven cohorts across the three evaluation datasets and use the same cohort assignments for both backbones.

\subsection{Surrogate Architecture}

For our experiments, we use Swin UNETR and nnFormer as segmentation backbones. For both backbones, the first convolutional layer produces 48 feature maps from the four MRI modalities. We then compute 30 intensity and texture descriptors per map over brain voxels outside the annotated tumor (Appendix~\ref{app:patient-descriptors}). The resulting 1,440 features form the surrogate input $h_i$ for patient $i$. The surrogate model also uses a projection head $p$ to map the patient features $h_i$ to a 256-dimensional patient code $z_i$. From this code, the decoders predict two low-rank factors for the projection weights in each adapted attention layer, along with an additive update to the segmentation head.

\subsection{Protocol}

We hold out each of the seven cohorts in turn and train the surrogate on the remaining six. Each split defines a \emph{fold}. Within a fold, the six cohorts that provide the surrogate data ($\mathcal{S}$) for training are the \emph{source cohorts}. The held-out cohort provides the withdrawable data ($\mathcal{W}$) and serves as the \emph{target cohort} for evaluating adaptation. We rotate the target so that every patient is included in the corresponding held-out withdrawal experiments.

\paragraph{Surrogate Training.}
We define \emph{conditioning} as the choice of patients whose MRI features the frozen surrogate uses to generate an adapter. \emph{Source conditioning} uses features from all patients in the source cohorts, while \emph{target conditioning} uses features from all patients in the held-out cohort.
Within each source cohort, we draw ten bootstrap samples of 32 patients with replacement and fit one adapter per sample. For each backbone, we train the surrogate on the resulting sixty adapter updates. The frozen surrogate then predicts individual patient contributions.

\paragraph{Ablations.}
Both backbones in our experiments have four encoder stages. Early encoder stages capture fine local detail, while deeper stages capture progressively broader spatial context.
For both backbones, we compare source and target conditioning with projection updates in all four stages. We use source conditioning as an ablation to test whether conditioning the adapter on the held-out cohort improves segmentation performance compared with conditioning on the source cohorts. We extract patient features using ground-truth tumor masks and evaluate both adapters on the same held-out cohort. With target conditioning, we apply projection updates to all four stages or restrict them to either stage~1 or stages~2--4, using the same surrogate updates throughout.

\looseness=-1
To evaluate the surrogate adapters, we use the frozen backbone as a reference for segmentation performance before adaptation, and full fine-tuning and standard LoRA as supervised baselines trained on source patients. Full fine-tuning updates all model parameters, while LoRA adapts the attention projection layers in all four encoder stages of both backbones.

\paragraph{Withdrawal.}
For each held-out cohort, we simulate patient withdrawal in five random orders shared by both backbones. A \emph{withdrawal level} specifies the percentage of patients in the cohort whose contributions we remove. In each run, we progressively subtract patient contributions from the cohort sum and use the mean of the remaining contributions to update the target-conditioned adapter. We evaluate the same held-out patients at every level. We average whole-tumor Dice scores within each cohort, weight the cohort means equally, and report the mean and standard deviation across the five withdrawal orders.
As a check, we rebuild the adapter from the features of the remaining patients at various withdrawal levels and compare per-patient Dice between the two adapters.

\section{Results}
\paragraph{Segmentation Performance.}
We first compare both frozen backbones with the supervised baselines (Table~\ref{tab:segmentation} and Appendix~\ref{app:cohort-performance}). Standard LoRA and full fine-tuning substantially improved mean whole-tumor Dice for both models. Swin UNETR gained 9.63 and 11.24 percentage points, respectively, and nnFormer gained 21.12 and 21.73.

The target-conditioned surrogate adapt\-ers also improved Dice. Updating the first encoder stage outperformed stages~2--4, gaining 7.18 points over frozen Swin UNETR and 17.20 over frozen nnFormer. With all four stages, gains over source conditioning were 4.16 and 0.18 points, respectively.

\Needspace{17\baselineskip}
\begin{wraptable}{r}{0.50\textwidth}
    \vspace{-\intextsep}
    \centering
    \caption{\raggedright Whole-tumor Dice (\%), averaged across the seven held-out cohorts}
    \label{tab:segmentation}
    \small
    \setlength{\tabcolsep}{3pt}
    \begin{tabular*}{\linewidth}{@{\extracolsep{\fill}}lrr@{}}
        \toprule
        Method & Swin UNETR & nnFormer \\
        \midrule
        Frozen backbone  & 78.06 & 64.26 \\
        LoRA (All stages) & 87.69 & 85.38 \\
        Full fine-tuning & 89.30 & 85.99 \\
        \midrule
        \multicolumn{3}{@{}l}{\emph{Surrogate (conditioning)}} \\
        \midrule[0.25pt]
        All stages (source)  & 79.90 & 81.35 \\
        All stages (target)  & 84.06 & 81.53 \\
        Stages 2--4 (target) & 81.08 & 68.36 \\
        Stage 1 (target)     & 85.24 & 81.47 \\
        \bottomrule
    \end{tabular*}
\end{wraptable}
\paragraph{Progressive Withdrawal.}
Since stage~1 gave the best target-conditioned Dice for Swin UNETR and nearly matched all-stage Dice for nnFormer, we used this setting for withdrawal. We withdrew contributions in five random patient orders per held-out cohort in 0.5-point steps from 0 to 100\% (\hyperref[res:withdrawal]{Result~\ref*{res:withdrawal}}).
Through 75\% withdrawal, mean Dice changed by at most 0.17 points for Swin UNETR and 0.06 for nnFormer. For both backbones, mean Dice fell most sharply after 95\% withdrawal. For instance, from 98\% to 99.5\%, Dice fell for Swin UNETR (83.17\% to 79.79\%) and nnFormer (80.74\% to 71.79\%). Once all patient contributions were removed, predictions matched those of the frozen backbone for all evaluation patients.

\begin{table}[!htbp]
    \centering
    \refstepcounter{result}\label{res:withdrawal}%
    \begin{minipage}[c]{0.455\linewidth}
        \centering
        \small
        \setlength{\tabcolsep}{3pt}
        \renewcommand{\arraystretch}{1.2}
        \begin{tabular}{@{}lrr@{}}
            \toprule
            Withdrawn & Swin UNETR & nnFormer \\
            \midrule
            0\%   & $85.24 \pm 0.00$ & $81.47 \pm 0.00$ \\
            25\%  & $85.25 \pm 0.07$ & $81.49 \pm 0.10$ \\
            50\%  & $85.25 \pm 0.11$ & $81.49 \pm 0.07$ \\
            75\%  & $85.10 \pm 0.16$ & $81.44 \pm 0.15$ \\
            95\%  & $83.74 \pm 1.05$ & $80.98 \pm 0.62$ \\
            100\% & $78.06 \pm 0.00$ & $64.26 \pm 0.00$ \\
            \bottomrule
        \end{tabular}
    \end{minipage}\hfill
    \begin{minipage}[c]{0.52\linewidth}
        \centering
        \includegraphics[width=\linewidth]{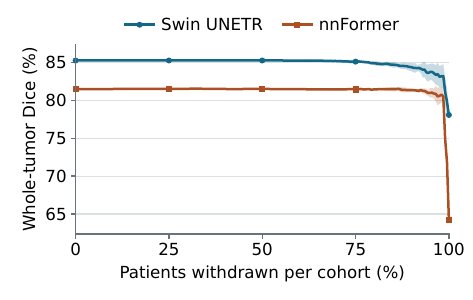}
    \end{minipage}\par\medskip
    Result~\theresult: Whole-tumor Dice (\%) during progressive patient withdrawal. Left: mean $\pm$ standard deviation across five orders at six withdrawal levels. Right: mean Dice from 0 to 100\% withdrawal in 0.5-point steps, with shading for $\pm$1 standard deviation.
\end{table}

\Needspace{6\baselineskip}
\paragraph{Verification.}
At all audited withdrawal levels, subtracting the stored updates of withdrawn patients reproduced the sum of the retained updates exactly. When we regenerated the retained updates, the largest absolute difference in per-patient Dice across the five orders was 0.6743 percentage points for Swin UNETR at 99\% withdrawal and 0.0017 percentage points for nnFormer at 95\% withdrawal.

\paragraph{Timing.}
Once patient contributions are stored, we can perform the adapter update for withdrawal entirely on CPUs without using GPUs. For a single patient withdrawal, a median update took 0.90 milliseconds for Swin UNETR and 11.22 milliseconds for nnFormer on an Intel Xeon Platinum 8570 CPU. When a patient withdraws after supervised fine-tuning, one way to honour the request exactly is to start again from the frozen backbone and either repeat full fine-tuning or refit the LoRA adapters using the remaining training patients. Our original source-cohort fits provide a reference for the time this would take. Swin UNETR training ran partly on NVIDIA H200 and L40S GPUs and took a median of 54.7 hours for standard LoRA and 23.8 hours for full fine-tuning per fold. For nnFormer on one NVIDIA H200, the corresponding medians were 6.9 and 17.5 hours.

\FloatBarrier
\section{Discussion}
The advantage of our technique is apparent when a patient has to be withdrawn from a cohort. We can update an adapter in milliseconds without refitting the model or revisiting the remaining patients. However, this flexibility comes at a cost in segmentation performance. With surrogate updates restricted to the first encoder stage, mean whole-tumor Dice before withdrawal was 2.5 to 4.5 percentage points lower across both backbones than with standard LoRA or full fine-tuning. This performance gap persisted when we extended the updates to all four encoder stages - mean Dice fell by 1.18 percentage points for Swin UNETR and remained nearly unchanged for nnFormer, suggesting that a single encoder stage was sufficient for target-conditioned adaptation in these cohorts.

Both backbones retained nearly all of the initial gain in mean Dice through 75\% random withdrawal. Most of the decline in mean Dice occurred after 95\% withdrawal. Averaging patient contributions offers one explanation for this pattern; when many patients contribute, removing one contribution usually has little effect on the cohort average. However, as fewer patients remain, each contribution carries more weight. Near full withdrawal, very few patients remained to contribute to the active cohort adapters, and segmentation performance approached that of the frozen backbone.

The clusters observed in the MRI features provided a basis for deciding which patients should contribute to the same adapter. Patients formed distinct clusters within UCSF-PDGM and UPenn-GBM (possibly reflecting shared scanner configurations within each cluster), while patients in Eurasia-GBM tended to cluster by acquisition site. When MRI features vary continuously, the boundaries between cohorts may be less clear. How to assign patients to adapters in that setting, and whether cohort-specific adaptation would yield similar gains in segmentation performance, remain open questions.

\section{Conclusion}
\begingroup
\setlength{\emergencystretch}{1em}
Honouring a withdrawal request requires knowing whose data still shape a model after a patient leaves a study. Across seven cohorts with distinct MRI characteristics, surrogate adapters improved whole-tumor glioma segmentation over both frozen backbones. Restricting encoder updates to the first stage gave the best surrogate result for Swin UNETR and nearly matched all-stage adaptation for nnFormer. Standard LoRA and full fine-tuning achieved higher scores before withdrawal.

After withdrawal of 75\% of patient contributions, both models retained nearly all of the gain over the frozen backbones. Removing one patient contribution took milliseconds on a CPU without retraining or revisiting the remaining scans. At every withdrawal level we audited, the updated sum exactly matched the sum of the retained contributions. This allowed us to verify removal even when segmentation performance changed little. Patients deserve the same care when they choose to withdraw as when they choose to participate, and our work shows that medical AI can be designed to honour both decisions.

\par\endgroup

\clearpage
\section*{Acknowledgments}
We gratefully acknowledge seed funding from the One-U RAI Seed Grant and access to the Redtail AI Factory supercomputer provided by the Center for High Performance Computing at the University of Utah.

\bibliography{bibliography}

\clearpage
\appendix
\raggedbottom
\section{Segmentation Performance by Cohort}
\label{app:cohort-performance}
\setcounter{table}{0}
\renewcommand{\thetable}{\Alph{section}\arabic{table}}
\renewcommand{\theHtable}{supp.\Alph{section}.\arabic{table}}

We report mean whole-tumor Dice on the held-out patients in each fold. The final row of each table gives the total patient count and the unweighted mean of the seven cohort scores. S and T denote source and target conditioning, and FT denotes fine-tuning.

\makeatletter
\let\cohortrows\@@input
\makeatother
\newcommand{\cohortscoretable}[2]{%
    \begin{table}[!ht]
        \centering
        \caption{#2}
        \label{tab:supp-#1-dice}
        \setlength{\tabcolsep}{1.3pt}
        \begin{tabular*}{\linewidth}{@{\extracolsep{\fill}}lrrrrrrrr@{}}
            \toprule
            & & \multicolumn{3}{c}{Reference models} & \multicolumn{4}{c}{Surrogate encoder stages} \\
            \cmidrule(lr){3-5}\cmidrule(lr){6-9}
            Cohort & Patients & Frozen & LoRA & Full FT & All (S) & All (T) & 2--4 (T) & 1 (T) \\
            \midrule
            \cohortrows{figures/#1-cohort-dice.tex}
            \bottomrule
        \end{tabular*}
    \end{table}%
}

\cohortscoretable{swin-unetr}{Mean whole-tumor Dice (\%) for Swin UNETR. Target conditioning at the first encoder stage improved Dice over the frozen backbone in all seven cohorts.}

\cohortscoretable{nnformer}{Mean whole-tumor Dice (\%) for nnFormer. Target conditioning at the first encoder stage produced the largest gains over the frozen backbone in UCSF-PDGM~2 and Karlsruhe, exceeding 22 percentage points in both cohorts.}

\clearpage
\section{Cohort Construction and Hyperparameters}
\label{app:cohort-settings}
\setcounter{table}{0}
\subsection{Cohort Construction}
\label{app:patient-descriptors}
\paragraph{Patient descriptors.}
We applied the first convolution of each frozen backbone to the four MRI modalities and summarised the resulting 48 feature maps. We defined the region outside the tumor as voxels with a nonzero value in at least one modality and a zero value in the ground-truth tumor mask. For each map, we computed nine percentiles (1st, 5th, 10th, 25th, 50th, 75th, 90th, 95th and 99th), the mean, standard deviation, skewness, kurtosis, 64-bin histogram entropy and nonzero coverage. Fifteen texture measures summarised differences at 2 and 4\,mm along the three spatial axes. This yielded 30 descriptors per map and 1,440 per patient.

\paragraph{Spectral clustering.}
We used the Swin UNETR descriptors to establish a common partition for both backbones. We rank-transformed each descriptor to a standard normal scale across all patients included in clustering and multiplied the texture descriptors by 1.5. Using Euclidean distance, we selected the three nearest neighbours of each patient, added a self-link and symmetrised the graph. Spectral clustering with QR-based label assignment and seed~42 produced eleven clusters.

\paragraph{Evaluation cohorts.}
We combined the spectral assignments with acquisition metadata to define the seven evaluation cohorts in Table~\ref{tab:supp-acquisitions}. Two clusters accounted for most UCSF-PDGM patients, and we manually assigned nine patients from two other clusters to UCSF-PDGM~2. Two clusters defined the UPenn-GBM cohorts. For the three selected Eurasia-GBM sites, patients from the same site and scanner contributed to one cohort even when the original spectral assignments differed. We used these memberships for both backbones. For Figure~\ref{fig:swin-evaluation-cohorts} in the main paper, we projected the 698 patients using t-SNE with perplexity~30, PCA initialisation, 2,000 iterations and seed~42.

\begin{table}[!ht]
    \centering
    \caption{Scanner configurations and patient counts for the seven evaluation cohorts. All scans were acquired at 3\,T.}
    \label{tab:supp-acquisitions}
    \begin{tabular*}{\linewidth}{@{\extracolsep{\fill}}llr@{}}
        \toprule
        Cohort & Scanner & Patients \\
        \midrule
        UCSF-PDGM 1 & GE Discovery 750 & 164 \\
        UCSF-PDGM 2 & GE Discovery 750 & 206 \\
        UPenn-GBM 1 & Siemens TrioTim & 59 \\
        UPenn-GBM 2 & Siemens TrioTim & 73 \\
        Eurasia-GBM, Bologna & Siemens Skyra & 107 \\
        Eurasia-GBM, Karlsruhe & Siemens Vida & 49 \\
        Eurasia-GBM, Novosibirsk & Philips Ingenia Elition & 40 \\
        \midrule
        Total & & 698 \\
        \bottomrule
    \end{tabular*}
\end{table}

\clearpage
\subsection{Training Hyperparameters}
\paragraph{Backbones.}
We trained both backbones on the same 300 BraTS patients and used 58 for validation. Each patient supplied one $128^3$-voxel crop per epoch. We used AdamW with weight decay $10^{-5}$ and sigmoid Dice loss. The learning rate increased to $10^{-4}$ over 50 warmup epochs and then followed a cosine schedule with a 300-epoch horizon. We used the weights at epoch~100 for both backbones.

\begin{table}[!ht]
    \centering
    \caption{Optimisation settings for adaptation. Paired learning rates and weight decays apply to the LoRA parameters and the task head, respectively.}
    \label{tab:supp-optimisation}
    \begin{tabular*}{\linewidth}{@{\extracolsep{\fill}}lllr@{}}
        \toprule
        Fit & AdamW learning rate & Weight decay & Epochs \\
        \midrule
        Bootstrap adapter & $3\times10^{-3}$, $10^{-3}$ & $0$, $10^{-2}$ & 300 \\
        Surrogate & $3\times10^{-4}$ & $10^{-4}$ & 150 \\
        Standard LoRA & $3\times10^{-3}$, $10^{-3}$ & $0$, $10^{-2}$ & 300 \\
        Full fine-tuning & $10^{-5}$ & $10^{-5}$ & Up to 100 \\
        \bottomrule
    \end{tabular*}
\end{table}

\paragraph{Bootstrap adapters.}
In each fold, we fitted ten adapters per source cohort on samples of 32 patients drawn with replacement. We used rank~4 and scaling parameter $\alpha=8$ for the attention projections and trained the task head jointly. Each optimisation step used one $128^3$-voxel crop. The objective combined binary cross-entropy and sigmoid Dice loss with squared prediction and label terms in the denominator. We kept the learning rates constant and clipped the gradient norm at~5.

\paragraph{Surrogate.}
For each backbone and fold, the surrogate received the 1,440 raw descriptors from the corresponding backbone. The patient encoder applied layer normalisation, a hidden layer of width 3,072 and a GELU nonlinearity to produce a 256-dimensional code. We trained the encoder and decoders jointly against the sixty fitted updates using squared reconstruction error. We used two warmup epochs followed by cosine decay to $1.5\times10^{-5}$ and clipped the gradient norm at~1. The stage ablations used the same trained surrogate and task-head update.

\paragraph{Supervised baselines.}
Within each source cohort, we reserved approximately 20\% of patients for validation. Standard LoRA used the bootstrap adapter settings on the pooled source training patients. Full fine-tuning used sigmoid Dice loss and cosine learning-rate decay. We sampled two $128^3$-voxel crops per patient and accumulated gradients over four patients per update. For both baselines, we validated every five epochs and selected the checkpoint with the highest mean Dice across source cohorts. Full fine-tuning stopped after four validation checks without improvement or at epoch~100. For held-out scoring, we used $128^3$-voxel windows with 60\% overlap, constant blending weights and a probability threshold of~0.5.

\end{document}